\documentclass{article}
\usepackage{ijcai26}

\usepackage{times}
\usepackage{soul}
\usepackage{url}
\usepackage[hidelinks]{hyperref}
\usepackage[utf8]{inputenc}
\usepackage[small]{caption}
\usepackage{graphicx}
\usepackage{amsmath}
\usepackage{amsthm}
\usepackage{booktabs}
\usepackage{algorithm}
\usepackage{algorithmic}
\usepackage[switch]{lineno}
\usepackage{amssymb}
\usepackage{float}     
\usepackage{placeins}  
\usepackage[T1,OT1]{fontenc}  
\usepackage[pass]{geometry}  

\graphicspath{{./}{figures/}{IJCAI_globalsouthAI_2026/}{IJCAI_globalsouthAI_2026/figures/}{final_supplementary_assets/}}

\title{Beyond Easy-to-Hard: Investigating Tag-Entropy-Based Training Order in Graph Neural Networks}

\author{
Dulara Madhusanka$^1$\and
Sanka Mohottala$^2$\and
Asiri Gawesha Lindamulage$^1$\and
Savini Kommalage$^1$\and
Don Chanuka Udayanga Karawita$^3$\and
Mahima Weerasinghe$^1$\and
Dharshana Kasthurirathna$^4$\And
Charith Abhayaratne$^5$\\
\affiliations
$^1$Sri Lanka Institute of Information Technology, Sri Lanka\\
$^2$University of Sri Jayewardenepura, Sri Lanka\\
$^3$Dartxtool, Australia\\
$^4$University of Colombo School of Computing, Sri Lanka\\
$^5$The University of Sheffield, United Kingdom
\emails
\{it24101566, it24100641\}@my.sliit.lk, \{asiri.l, mahima.w\}@sliit.lk,\\
sanka@sjp.ac.lk,
chanuka.k@dartxtool.com,
dka@ucsc.cmb.ac.lk,
c.abhayaratne@sheffield.ac.uk
}

\begin{document}

\maketitle

\begin{abstract}

Graph neural networks are conventionally trained using randomly sampled data, despite substantial differences in the informational complexity of individual graphs. Curriculum learning provides a structured alternative by controlling the order in which training samples are introduced. However, existing graph curricula often depend on model-derived signals or dataset-specific structural measures, limiting their efficiency and transferability. We introduce Tag Entropy, an architecture- and structure-agnostic graph difficulty measure derived from the normalized Shannon entropy of node attributes. It supports discrete node tags and high-dimensional categorical features through a lossless encoding that preserves joint attribute states. We evaluate easy-to-hard Tag Entropy CL against random training on MUTAG, PROTEINS, NCI1, and OGBG-MOLHIV, and conduct an additional hard-to-easy Anti-CL analysis on the three TU datasets. Easy-to-hard ordering improves GIN accuracy on PROTEINS from 74.11\% to 77.86\% and GAT accuracy on MUTAG from 69.47\% to 73.68\%. Conversely, hard-to-easy ordering achieves the best GCN result on MUTAG, reaching 76.84\% compared with 73.68\% under random training. These findings demonstrate the value of graph difficulty-based ordering while showing that easy-to-hard progression is not universally optimal.
\end{abstract}



\section{Introduction}

Graph-structured data is widely used in molecular property prediction, protein analysis, social networks, and program reasoning \cite{gilmer2017neural,hu2020ogb}. Graph Neural Networks (GNNs) learn representations through message passing and support node classification, link prediction, and graph classification \cite{kipf2016gcn,velickovic2017gat,xu2018gin}. Graph classification is particularly challenging because graphs within the same dataset can differ substantially in topology, size, and node attributes \cite{morris2020tudataset,yan2018spatial}.

Curriculum Learning (CL) replaces random sampling with an easy-to-hard training progression that can improve convergence and generalization \cite{bengio2009,weinshall2018ttcl,zhou2023curbench}. Its effectiveness depends on the scoring function used to estimate sample difficulty. Existing approaches commonly derive difficulty from model-dependent signals, such as loss or confidence \cite{weinshall2018ttcl,jiang2015spl}, or from domain-specific structural heuristics \cite{gu2021currmg,zhang2022learning}. The former require pre-training or repeated computation, while the latter may not transfer across datasets.

Although generalizable pre-defined difficulty measures exist for text and images \cite{platanios2019,jarcua2024cbm}, no comparable measure has been established for graphs. We address this gap with Tag Entropy, a static, model- and structure-agnostic score derived from the normalized Shannon entropy of a graph's node-attribute distribution. Since it depends only on the node-attribute multiset, the score isolates attribute heterogeneity from structural variation.

We evaluate Tag Entropy using both easy-to-hard curriculum and hard-to-easy anti-curriculum ordering to examine whether the preferred direction depends on the dataset and GNN architecture. Our contributions are:

\begin{itemize}
    \item We introduce Tag Entropy, an information-theoretic scoring function for model-independent difficulty estimation in graphs with categorical node attributes.

    \item We evaluate conventional CL across four datasets, three GNN backbones, and twelve baselines, achieving the best result in 4 of 12 dataset--backbone settings without auxiliary networks or per-iteration scoring.

    \item We conduct an additional ordering-direction analysis on three TU datasets, showing that Anti-CL can benefit specific dataset--architecture combinations, although CL is generally more reliable.

    \item Code and experimental configurations are publicly available\footnote{\href{https://github.com/Brain-Inspired-Intelligence-Lab/graph-tag-entropy}{GitHub repository}}.
\end{itemize}
The remainder of this paper is organized as follows. Section~\ref{sec:related_work} reviews related work on GNN expressiveness and CL. Section~\ref{sec:methodology} details the Tag Entropy score, the root-pacing schedule, and the unified tag representation. Section~\ref{sec:experiments} describes the experimental setup, Section~\ref{sec:results} presents and discusses results, and Section~\ref{sec:conclusion} concludes with future directions.

\section{Related Work}
\label{sec:related_work}

\subsection{Graph Neural Networks}
GNNs learn node and graph representations through recursive neighborhood aggregation. We evaluate GCN \cite{kipf2016gcn}, GAT \cite{velickovic2017gat}, and GIN \cite{xu2018gin} because they represent three distinct aggregation mechanisms: degree-normalized convolution, attention-weighted aggregation, and injective aggregation designed to match the discriminative power of the 1-dimensional Weisfeiler--Lehman test. These complementary architectures allow us to assess whether the proposed difficulty score generalizes across different message-passing mechanisms.

\subsection{Curriculum Learning}
Curriculum Learning (CL) organizes training samples from easy to difficult to improve optimization \cite{bengio2009,wang2021survey}. Methods such as Self-Paced Learning \cite{jiang2015spl} and SuperLoss \cite{castells2020superloss} estimate difficulty from training loss, but such model-dependent signals may vary across architectures and training iterations. Anti-curriculum learning reverses this ordering by presenting difficult samples first, providing an alternative for examining the effect of ordering direction.

\subsection{Curriculum Learning for Graphs}
CL for graph-structured data remains an emerging area. CurBench \cite{zhou2023curbench} benchmarks CL strategies for GNNs and highlights the absence of a universally effective graph difficulty measure. Existing methods commonly rely on model loss or structural heuristics such as graph size, node degree, and edge density, which may not capture attribute-level informational complexity. We address this limitation using a static, model- and structure-agnostic score for deterministic sample ordering.

\section{Methodology}
\label{sec:methodology}

We propose a sample-ordering framework for GNN training based on graph attribute complexity. The framework consists of two primary components: (1) Tag Entropy difficulty scoring and (2) a dynamic root-pacing schedule. Using the same difficulty ranking, we investigate both curriculum learning, which presents graphs from lower to higher Tag Entropy, and anti-curriculum learning, which reverses this order.

\subsection{Preliminaries: Curriculum and Anti-Curriculum Learning}
\label{sec:preliminaries}

Curriculum Learning (CL) is a training strategy inspired by human learning, in which training progresses systematically from simpler concepts to more complex ones \cite{bengio2009,wang2021survey}. CL uses a \textit{scoring function} to estimate the difficulty of each training sample and rank the dataset, with training beginning on easier samples before progressively introducing more difficult ones.

Anti-curriculum learning (Anti-CL) follows the opposite ordering, beginning with the most difficult samples and progressively introducing easier ones. Comparing these directions allows us to examine whether easy-to-hard progression is inherently preferable for GNN training or depends on the dataset and model architecture.

The rate at which new samples are introduced is governed by a \textit{pacing function}, which controls the trajectory of data exposure over time. Therefore, both CL and Anti-CL require an objective scoring function to rank samples and an appropriate pacing schedule to control their progressive introduction.

\subsection{Scoring Function: Tag Entropy}
\label{sec:tag_entropy}

In graph datasets, a node \textit{tag} is a discrete categorical attribute associated with a node, such as an atom type in a molecular graph or a categorical node label in a benchmark dataset. For datasets containing high-dimensional categorical node features, each unique feature vector is treated as a joint tag through a lossless encoding procedure that preserves the complete attribute state.

We hypothesize that graphs with more evenly distributed node tags present greater attribute heterogeneity than graphs dominated by a small number of repeated tags. Tag Entropy measures this heterogeneity and serves as a model-independent proxy for graph difficulty.

For a graph with $N$ nodes and distinct integer tags $\mathcal{T}=\{t_1,\dots,t_K\}$, the empirical probability of tag $t_i$ is
\begin{equation}
p_i = \frac{\text{count}(t_i)}{N}.
\end{equation}
The graph-level Shannon entropy is computed as
\begin{equation}
H = -\sum_{i=1}^{K} p_i \log(p_i+\varepsilon),
\end{equation}
where $\varepsilon=10^{-12}$. To bound the metric across varying tag cardinalities, we normalize it by the maximum possible entropy:
\begin{equation}
H_{\max}=\log(K), \quad \text{for } K>1.
\end{equation}
The final normalized difficulty score, Tag Entropy, is
\begin{equation}
H_{\mathrm{norm}}=\frac{H}{H_{\max}}.
\end{equation}

A low $H_{\mathrm{norm}}$ indicates a homogeneous node-tag distribution, whereas $H_{\mathrm{norm}}\approx1$ indicates that the observed tags are distributed more evenly. CL orders graphs in ascending $H_{\mathrm{norm}}$, from lower to higher estimated difficulty, while Anti-CL reverses this ranking.

\begin{figure}[htbp]
    \centering
    \includegraphics[width=\linewidth]{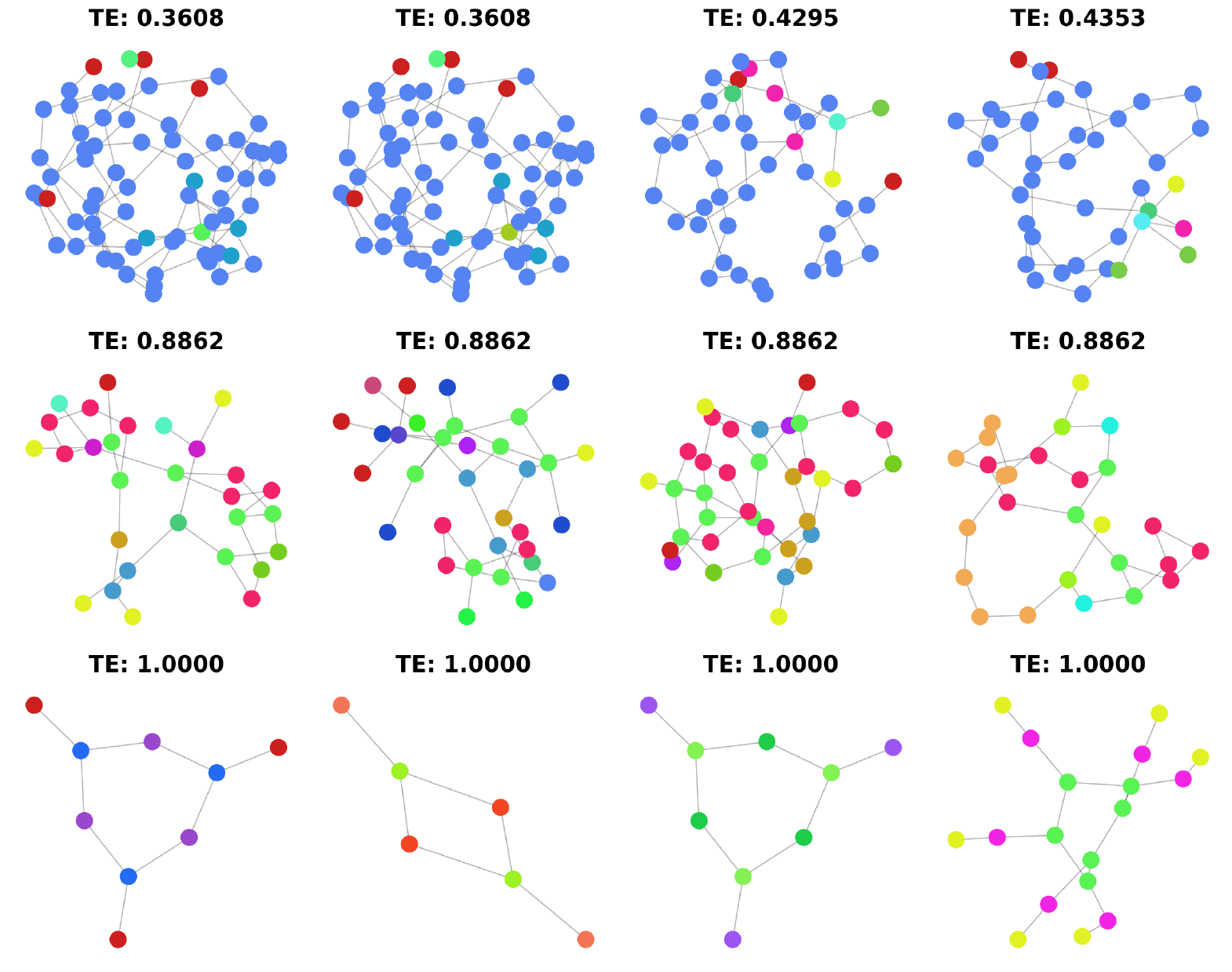}
    
    \caption{Tag Entropy (TE) scores for representative OGBG-MOLHIV graphs. The 9D-to-discrete tag mapping captures unique atom-state patterns, where low entropy indicates homogeneous structures and high entropy reflects diverse, information-rich chemo-structural configurations..}
    
    \label{fig:ogbg_tag_entropy}
\end{figure}

\subsection{Pacing Function}
To dictate the proportion of data available at training epoch $t$, we employ a root-based pacing schedule. Let $c_0$ be the initial data proportion and $T$ the total curriculum epochs. The competence function is:
\begin{equation}
c(t) = \min\left(1, \sqrt{\frac{t}{T}(1 - c_0^2) + c_0^2}\right)
\end{equation}
This schedule ensures a rapid initial introduction of data complexity that gradually tapers off as the model approaches the full dataset distribution.

\subsection{Unified Tag Representation Across Datasets}

For PROTEINS, MUTAG, and NCI1, each node has a single discrete tag, allowing Tag Entropy to be computed directly from the distribution of integer node labels. In contrast, OGBG-MOLHIV represents each node using a 9-dimensional categorical feature vector. We map every unique feature tuple across the dataset to a unique integer identifier, converting these features into the same single-tag representation while preserving each node's joint categorical state. The standard Tag Entropy formulation is then applied without modification.

\subsection{Computational Complexity}

For a graph with $N$ nodes and $K$ observed tags, Tag Entropy requires $\mathcal{O}(N)$ time to construct the tag-frequency distribution and $\mathcal{O}(K)$ time and memory to compute entropy, giving an overall $\mathcal{O}(N)$ scoring cost per graph and $\mathcal{O}(\sum_G |V_G|)$ across the dataset since $K\leq N$. For $d$-dimensional categorical features, tuple encoding costs $\mathcal{O}(dN)$, while ranking $M$ graphs adds a one-time $\mathcal{O}(M\log M)$ cost. As the score is edge-independent and computed only once before training, it introduces no per-iteration scoring overhead and can be reused across architectures and runs.

\section{Experimental Setup}
\label{sec:experiments}

\subsection{Datasets}

We evaluate the framework on four binary graph-classification benchmarks spanning 188 to 41,127 graphs and 3 to 382 observed node-tag states. The first three datasets are obtained from the TU collection and evaluated using accuracy, while OGBG-MOLHIV follows the OGB convention of ROC-AUC. 

\begin{itemize}
    \item \textbf{PROTEINS}: 1,113 protein graphs with 3 node-tag types representing secondary-structure elements \cite{morris2020tudataset}.

    \item \textbf{MUTAG}: 188 molecular graphs for mutagenicity classification, with 7 node-tag types representing atom categories \cite{morris2020tudataset}.

    \item \textbf{NCI1}: 4,110 molecular graphs for anticancer activity classification, with 37 node-tag types representing atom categories \cite{morris2020tudataset}.

    \item \textbf{OGBG-MOLHIV}: 41,127 molecular graphs for predicting whether a molecule inhibits HIV replication \cite{hu2020ogb}. Its 9-dimensional categorical atom features produce 382 observed joint tag states after tuple encoding.
\end{itemize}
\subsection{Implementation Details}

All models are optimized using Adam, with an initial learning rate of 0.01 for PROTEINS, MUTAG, and NCI1, and 0.001 for OGBG-MOLHIV. Each dataset is divided into training, validation, and test sets using an 80:10:10 ratio, following the CurBench evaluation protocol \cite{zhou2023curbench}. The root-pacing schedule \cite{platanios2019} uses $c_0=0.2$ and reaches full dataset exposure at $T=200$. Each configuration is evaluated over five seeds (42, 666, 777, 888, and 999), and performance is reported as mean test accuracy or ROC-AUC with standard deviation. Due to its greater computational requirements, OGBG-MOLHIV is excluded from the CL--Anti-CL ordering-direction analysis. Complete model configurations, dataset-specific settings, and hyperparameter ranges are provided in the supplementary material.


\section{Results and Discussion}
\label{sec:results}

\subsection{Main Performance Comparison}

Tables~\ref{tab:results_gcn}, \ref{tab:results_gat}, and
\ref{tab:results_gin} compare conventional Tag Entropy CL with
Non-CL training and the CurBench baselines: SPL
\cite{jiang2015spl}, TTCL \cite{weinshall2018ttcl}, MCL
\cite{zhou2018mcl}, ScreenerNet \cite{kim2018screenernet}, LRE
\cite{ren2018lre}, MW-Net \cite{shu2019mwnet}, DCL
\cite{saxena2019dcl}, DDS \cite{wang2020dds}, DIHCL
\cite{zhou2020dihcl}, SuperLoss \cite{castells2020superloss}, and
Adaptive CL \cite{kong2021adaptivecl}. Baseline results are obtained
from CurBench \cite{zhou2023curbench}.

Tag Entropy CL achieves the best performance in 4 of the 12
dataset--backbone settings and outperforms Non-CL in 8 settings.
It performs particularly well with GAT, obtaining the highest
accuracy on MUTAG and NCI1. The largest improvement occurs with
GIN on PROTEINS, where accuracy increases from 74.11\% to
77.86\%. On OGBG-MOLHIV, it remains competitive but does not
surpass the best baseline.

Table~\ref{tab:ordering_direction} compares easy-to-hard CL and
hard-to-easy Anti-CL on the three TU datasets. Anti-CL outperforms
Non-CL in seven of nine settings but surpasses CL in only two:
GCN on MUTAG and GIN on NCI1. Its largest gain occurs with GCN
on MUTAG, where accuracy increases from 73.68\% to 76.84\%.
Thus, CL is generally more reliable, although the preferred
ordering direction can vary across datasets and architectures.

\begin{table}[htbp]
    \centering
    \resizebox{\columnwidth}{!}{%
    \begin{tabular}{lcccc}
        \toprule
        \textbf{Method} & \textbf{MUTAG} & \textbf{PROTEINS} & \textbf{NCI1} & \textbf{ogbg-molhiv} \\
        \midrule
        Non-CL & 73.68$_{2.11}$ & 70.71$_{4.20}$ & 69.59$_{1.23}$ & 75.84$_{1.02}$ \\
        SPL  & 71.58$_{7.14}$ & 69.46$_{5.91}$ & 68.42$_{1.90}$ & \textbf{77.41$_{1.15}$} \\
        TTCL  & 70.52$_{7.14}$ & 72.68$_{7.63}$ & 70.90$_{2.21}$ & 75.89$_{0.81}$ \\
        MCL  & 71.58$_{7.14}$ & 70.54$_{5.15}$ & 68.56$_{1.04}$ & 74.10$_{1.40}$ \\
        ScreenerNet  & 72.63$_{3.94}$ & 71.96$_{5.61}$ & 69.78$_{2.22}$ & 73.71$_{0.45}$ \\
        LRE  & 70.52$_{9.18}$ & 68.03$_{6.17}$ & 58.23$_{1.60}$ & 73.74$_{1.48}$ \\
        MW-Net  & 74.73$_{2.11}$ & 70.54$_{4.55}$ & 68.71$_{1.78}$ & 75.57$_{1.03}$ \\
        DCL  & 74.73$_{2.11}$ & 71.96$_{3.46}$ & 70.51$_{0.66}$ & 75.78$_{1.39}$ \\
        DDS  & 74.74$_{3.94}$ & \textbf{73.21$_{4.41}$} & 71.39$_{1.29}$ & 70.48$_{3.02}$ \\
        DIHCL & 71.58$_{5.37}$ & 73.03$_{3.59}$ & 67.40$_{1.71}$ & 70.47$_{2.10}$ \\
        SuperLoss  & 71.58$_{5.37}$ & 72.32$_{3.44}$ & 70.22$_{2.00}$ & 75.97$_{1.03}$ \\
        Adaptive CL & 73.68$_{3.33}$ & 72.68$_{4.84}$ & 69.88$_{2.17}$ & 75.49$_{1.13}$ \\
        \midrule
        \textbf{Tag Entropy (CL)} 
        & 72.63$_{6.14}$ 
        & 71.43$_{2.75}$ 
        & \textbf{71.49$_{2.84}$} 
        & 75.86$_{1.16}$ \\

        \bottomrule
    \end{tabular}%
    }
    \caption{Performance comparison (GCN Backbone). Test metrics are accuracy (\%) for MUTAG, PROTEINS, and NCI1, and ROC-AUC (\%) for ogbg-molhiv. Subscripts denote standard deviation.}
    \label{tab:results_gcn}
\end{table}

\begin{table}[htbp]
    \centering
    \resizebox{\columnwidth}{!}{%
    \begin{tabular}{lcccc}
        \toprule
        \textbf{Method} & \textbf{MUTAG} & \textbf{PROTEINS} & \textbf{NCI1} & \textbf{ogbg-molhiv} \\
        \midrule
        Non-CL & 69.47$_{6.14}$ & 64.46$_{2.96}$ & 56.74$_{2.86}$ & 68.07$_{2.34}$ \\
        SPL  & 64.21$_{11.72}$ & 69.29$_{6.93}$ & 56.49$_{2.61}$ & 69.69$_{2.38}$ \\
        TTCL  & 69.47$_{6.98}$ & \textbf{69.82$_{7.13}$} & 56.79$_{1.40}$ & 68.27$_{2.04}$ \\
        MCL  & 64.21$_{11.24}$ & 69.64$_{6.29}$ & 57.56$_{2.63}$ & 69.25$_{3.06}$ \\
        ScreenerNet  & 64.21$_{8.42}$ & 65.71$_{5.25}$ & 54.55$_{2.64}$ & 71.13$_{2.07}$ \\
        LRE  & 66.31$_{11.34}$ & 66.43$_{1.84}$ & 54.11$_{2.32}$ & 66.59$_{2.45}$ \\
        MW-Net  & 61.84$_{9.40}$ & 66.78$_{3.01}$ & 57.56$_{2.29}$ & 68.54$_{3.76}$ \\
        DCL  & 67.37$_{14.28}$ & 68.03$_{7.39}$ & 59.37$_{1.59}$ & \textbf{72.64$_{1.16}$} \\
        DDS  & 66.31$_{7.14}$ & 67.14$_{3.31}$ & 53.24$_{1.81}$ & 68.50$_{2.05}$ \\
        DIHCL  & 72.63$_{8.42}$ & 65.00$_{6.81}$ & 57.18$_{1.73}$ & 69.07$_{2.79}$ \\
        SuperLoss  & 67.37$_{13.06}$ & 63.93$_{2.63}$ & 57.08$_{2.27}$ & 70.58$_{1.52}$ \\
        Adaptive CL  & 67.37$_{10.21}$ & 68.39$_{3.07}$ & 57.61$_{2.22}$ & 69.71$_{1.84}$ \\
        \midrule
        \textbf{Tag Entropy (CL)}
        & \textbf{73.68$_{6.45}$}
        & 66.43$_{5.42}$
        & \textbf{59.51$_{2.49}$}
        & 69.10$_{2.82}$ \\

        \bottomrule
    \end{tabular}%
    }
    \caption{Performance comparison (GAT Backbone). Test metrics are Accuracy (\%) for MUTAG, PROTEINS, and NCI1, and ROC-AUC (\%) for ogbg-molhiv. Subscripts denote standard deviation.}
    \label{tab:results_gat}
\end{table}

\begin{table}[htbp]
    \centering
    \resizebox{\columnwidth}{!}{%
    \begin{tabular}{lcccc}
        \toprule
        \textbf{Method} & \textbf{MUTAG} & \textbf{PROTEINS} & \textbf{NCI1} & \textbf{ogbg-molhiv} \\
        \midrule
        Non-CL & 86.84$_{7.90}$ & 74.11$_{4.24}$ & 79.32$_{1.40}$ & 74.72$_{1.36}$ \\
        SPL  & 82.10$_{5.37}$ & 72.86$_{5.13}$ & 77.54$_{1.69}$ & \textbf{76.53$_{1.97}$} \\
        TTCL  & 84.21$_{7.44}$ & 75.71$_{2.36}$ & 80.24$_{1.67}$ & 75.13$_{1.55}$ \\
        MCL  & 84.21$_{6.45}$ & 75.72$_{3.93}$ & 75.67$_{1.00}$ & 74.20$_{0.48}$ \\
        ScreenerNet  & 82.10$_{7.14}$ & 75.71$_{1.82}$ & 79.61$_{1.09}$ & 74.39$_{1.24}$ \\
        LRE  & 78.95$_{3.72}$ & 72.68$_{5.46}$ & 71.41$_{1.71}$ & 73.49$_{2.36}$ \\
        MW-Net  & \textbf{88.42$_{2.10}$} & 73.75$_{4.10}$ & 79.22$_{1.21}$ & 75.22$_{0.80}$ \\
        DCL  & 85.26$_{8.42}$ & 74.11$_{3.14}$ & 79.66$_{1.39}$ & 75.23$_{2.22}$ \\
        DDS  & 85.26$_{3.94}$ & 70.31$_{2.78}$ & 77.62$_{3.58}$ & 72.85$_{2.67}$ \\
        DIHCL  & 85.53$_{4.36}$ & 73.75$_{4.54}$ & 76.55$_{1.70}$ & 72.43$_{1.80}$ \\
        SuperLoss  & 88.42$_{5.16}$ & 77.14$_{4.88}$ & \textbf{82.04$_{1.90}$} & 74.51$_{1.47}$ \\
        Adaptive CL  & 86.31$_{4.21}$ & 75.89$_{3.79}$ & 79.32$_{1.90}$ & 76.17$_{1.46}$ \\
        \midrule
        \textbf{Tag Entropy (CL)}
        & 84.21$_{12.90}$
        & \textbf{77.86$_{2.63}$}
        & 78.44$_{2.46}$
        & 74.54$_{1.66}$ \\

        \bottomrule
    \end{tabular}%
    }
    \caption{Performance comparison (GIN Backbone). Test metrics are Accuracy (\%) for MUTAG, PROTEINS, and NCI1, and ROC-AUC (\%) for ogbg-molhiv. Subscripts denote standard deviation.}
    \label{tab:results_gin}
\end{table}

\begin{table}[t]
\centering

\small
\begin{tabular}{llccc}
\toprule
\textbf{Backbone} & \textbf{Ordering} &
\textbf{MUTAG} & \textbf{PROTEINS} & \textbf{NCI1} \\
\midrule
GCN & CL      & 72.63$_{6.14}$ & \textbf{71.43$_{2.75}$} & \textbf{71.49$_{2.84}$} \\
    & Anti-CL & \textbf{76.84$_{7.98}$} & 68.21$_{5.94}$ & 71.39$_{2.96}$ \\
\midrule
GAT & CL      & \textbf{73.68$_{6.45}$} & \textbf{66.43$_{5.42}$} & \textbf{59.51$_{2.49}$} \\
    & Anti-CL & 71.58$_{4.27}$ & 64.64$_{6.88}$ & 58.00$_{3.44}$ \\
\midrule
GIN & CL      & \textbf{84.21$_{12.90}$} & \textbf{77.86$_{2.63}$} & 78.44$_{2.46}$ \\
    & Anti-CL & 83.16$_{8.65}$ & 76.25$_{2.57}$ & \textbf{79.86$_{1.65}$} \\
\bottomrule
\end{tabular}
\caption{Effect of Tag-Entropy-based ordering direction on the TU datasets. Results are mean test accuracy (\%) with standard deviation over five seeds.}
\label{tab:ordering_direction}
\end{table}

Beyond individual results, conventional Tag Entropy CL obtains
the most best-in-setting results, achieving four wins compared
with two each for DDS and SPL. A Friedman test across the fully evaluated methods, excluding
Anti-CL, and all 12 settings indicates significant performance
differences ($\chi^2=39.1$, $p<10^{-4}$). Among
methods obtaining at least two wins, Tag Entropy CL achieves a
better mean rank (5.17) than DDS (7.83) and SPL (8.00), while
never appearing among the three lowest-ranked methods.

The four wins span GCN, GAT, and GIN, supporting the applicability
of the precomputed score across different message-passing
architectures. Tag Entropy also requires neither auxiliary
networks nor per-step loss tracking, unlike DDS, MW-Net, and
SuperLoss. Nevertheless, performance remains dependent on the dataset and ordering direction, and Tag Entropy does not lead on the OGB benchmark.


\subsection{Hyperparameter Sensitivity and Tuning}

Limited tuning improved GAT performance to 72.32\% on PROTEINS and 61.36\% on NCI1, while remaining below the untuned 73.68\% on MUTAG. Tuned GCN achieved 74.73\% on MUTAG and 71.96\% on PROTEINS. For GIN on MUTAG, accuracy increased from 84.21\% to 85.26\%, while the standard deviation decreased from 12.90 to 4.40, indicating sensitivity to the training configuration. The complete search space and results are provided in the supplementary material.




\section{Conclusion and Future Work}
\label{sec:conclusion}

We introduced Tag Entropy, a static, model- and structure-agnostic score for ordering graphs with categorical node attributes. Across four datasets and three GNN backbones, easy-to-hard Tag Entropy CL achieves the best result in 4 of 12 settings and outperforms Non-CL training in 8, while Anti-CL benefits selected TU dataset--architecture settings, indicating that the preferred ordering direction is context dependent. Future work will extend Tag Entropy to continuous features, automatically select the ordering direction, and combine attribute- and structure-based difficulty measures.

\section*{Acknowledgment}
This work was supported by a research grant from the Sri Lanka Institute of
Information Technology, Sri Lanka (Grant No.\ PVC(R\&I)/RG/2025/12).

\bibliographystyle{named}
\bibliography{references}

\onecolumn  

\makeatletter
\input{size10.clo}  
\renewcommand\section{\@startsection{section}{1}{\z@}%
  {-3.5ex \@plus -1ex \@minus -.2ex}{2.3ex \@plus.2ex}{\normalfont\Large\bfseries}}
\renewcommand\subsection{\@startsection{subsection}{2}{\z@}%
  {-3.25ex\@plus -1ex \@minus -.2ex}{1.5ex \@plus .2ex}{\normalfont\large\bfseries}}
\def\@seccntformat#1{\csname the#1\endcsname\quad}
\makeatother
\newgeometry{onecolumn,top=0.68in,bottom=0.72in,left=0.76in,right=0.76in}  
\fussy  
\renewcommand{\encodingdefault}{T1}
\fontencoding{T1}\selectfont
\normalsize
\setlength{\aboverulesep}{.4ex}
\setlength{\belowrulesep}{.65ex}
\setlength{\heavyrulewidth}{.08em}
\setlength{\lightrulewidth}{.05em}
\setlength{\cmidrulewidth}{.03em}
\setlength{\cmidrulekern}{.5em}

\setcounter{section}{0}
\setcounter{subsection}{0}
\setcounter{table}{0}
\setcounter{figure}{0}
\setcounter{equation}{0}
\renewcommand{\thesection}{S\arabic{section}}
\renewcommand{\thesubsection}{S\arabic{section}.\arabic{subsection}}
\renewcommand{\thetable}{S\arabic{table}}
\renewcommand{\thefigure}{S\arabic{figure}}
\renewcommand{\theequation}{S\arabic{equation}}
\renewcommand{\theHsection}{S\arabic{section}}
\renewcommand{\theHsubsection}{S\arabic{section}.\arabic{subsection}}
\renewcommand{\theHtable}{S\arabic{table}}
\renewcommand{\theHfigure}{S\arabic{figure}}
\renewcommand{\theHequation}{S\arabic{equation}}

\raggedbottom  
\setlength{\parindent}{1em}
\setlength{\parskip}{0pt}
\setlength{\textfloatsep}{7pt plus 2pt minus 2pt}
\setlength{\floatsep}{7pt plus 2pt minus 2pt}
\setlength{\intextsep}{7pt plus 2pt minus 2pt}
\captionsetup{font=small,labelfont=bf,skip=4pt}

\begingroup
\null\vskip 2em%
\begin{center}%
  {\LARGE \vspace{-1.4em}\textbf{Supplementary Material for}\\[2pt]
  Beyond Easy-to-Hard: Investigating Tag-Entropy-Based Training Order
  in Graph Neural Networks\vspace{-0.7em}\par}%
  \vskip 1.5em%
  {\large \lineskip .5em%
    \begin{tabular}[t]{c}\end{tabular}\par}%
  \vskip 1em%
  {\large \par}%
\end{center}%
\par\vskip 1.5em
\endgroup

\section{Overview}
\label{sec:supp_overview}

This supplement reports the pacing analysis, selected tuning
configurations, tuned results, Tag Entropy distributions, and
representative graph visualizations. The tuned configurations are
additional sensitivity experiments and differ from the default
settings used in the main comparison.

\section{Pacing and Curriculum Sensitivity}
\label{sec:supp_pacing}

We analyze PROTEINS with GIN over five random seeds. Root pacing
outperforms linear, step, and exponential schedules. Joint and isolated
sweeps of initial competence $c_0$ and full-exposure epoch $T$ support
the selected configuration $c_0=0.20$ and $T=200$. The relationship
between curriculum duration and accuracy is non-monotonic.

\begin{table}[H]
\centering
\small
\begin{minipage}[t]{0.48\textwidth}
  \centering
  \textbf{(a) Pacing function}\\[2pt]
  \setlength{\tabcolsep}{6pt}
  \begin{tabular}{lcc}
    \toprule
    \textbf{Pacing} & \textbf{Acc. (\%)} & \textbf{Std. (\%)} \\
    \midrule
    Root        & \textbf{77.86} & 2.63 \\
    Linear      & 75.00          & 4.42 \\
    Step        & 74.82          & 2.31 \\
    Exponential & 73.39          & 6.04 \\
    \bottomrule
  \end{tabular}
\end{minipage}
\hfill
\begin{minipage}[t]{0.48\textwidth}
  \centering
  \textbf{(b) Coupled $c_0$ and $T$ sweep}\\[2pt]
  \setlength{\tabcolsep}{5pt}
  \begin{tabular}{cccc}
    \toprule
    $\boldsymbol{c_0}$ & $\boldsymbol{T}$ &
    \textbf{Acc. (\%)} & \textbf{Std. (\%)} \\
    \midrule
    0.10 & 120 & 75.36          & 1.74 \\
    0.15 & 160 & 74.82          & 4.30 \\
    0.20 & 200 & \textbf{77.86} & 2.63 \\
    0.25 & 240 & 75.72          & 4.52 \\
    0.30 & 280 & 76.79          & 3.73 \\
    \bottomrule
  \end{tabular}
\end{minipage}

\vspace{6pt}

\begin{minipage}[t]{0.48\textwidth}
  \centering
  \textbf{(c) $T$ sweep with $c_0=0.20$}\\[2pt]
  \setlength{\tabcolsep}{7pt}
  \begin{tabular}{ccc}
    \toprule
    $\boldsymbol{T}$ & \textbf{Acc. (\%)} & \textbf{Std. (\%)} \\
    \midrule
     80 & 77.32          & 3.87 \\
    120 & 76.61          & 2.71 \\
    160 & 75.71          & 3.59 \\
    180 & 74.11          & 3.79 \\
    200 & \textbf{77.86} & 2.63 \\
    \bottomrule
  \end{tabular}
\end{minipage}
\hfill
\begin{minipage}[t]{0.48\textwidth}
  \centering
  \textbf{(d) $c_0$ sweep with $T=200$}\\[2pt]
  \setlength{\tabcolsep}{7pt}
  \begin{tabular}{ccc}
    \toprule
    $\boldsymbol{c_0}$ & \textbf{Acc. (\%)} & \textbf{Std. (\%)} \\
    \midrule
    0.10 & 75.36          & 3.31 \\
    0.15 & 76.78          & 5.75 \\
    0.20 & \textbf{77.86} & \textbf{2.63} \\
    \bottomrule
  \end{tabular}
\end{minipage}
\caption{Pacing and curriculum-parameter sensitivity on PROTEINS
with GIN. All results are averaged over five random seeds.}
\label{tab:supp_pacing}
\end{table}

\begin{figure}[H]
  \centering
  \begin{minipage}{0.485\textwidth}
    \centering
    \includegraphics[width=\linewidth]{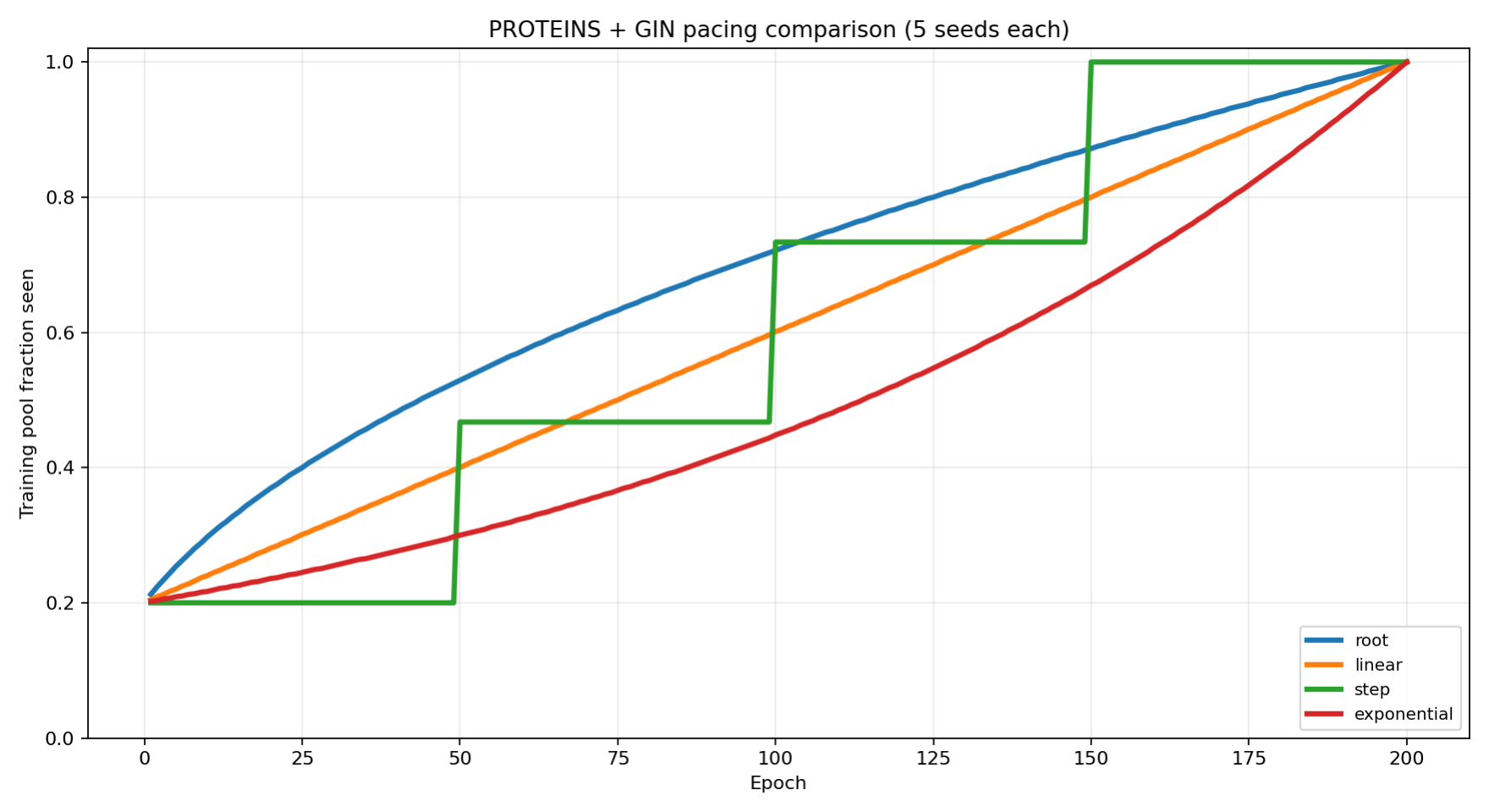}\\[-2pt]
    \textbf{(a) Pacing functions}
  \end{minipage}
  \hfill
  \begin{minipage}{0.485\textwidth}
    \centering
    \includegraphics[width=\linewidth]{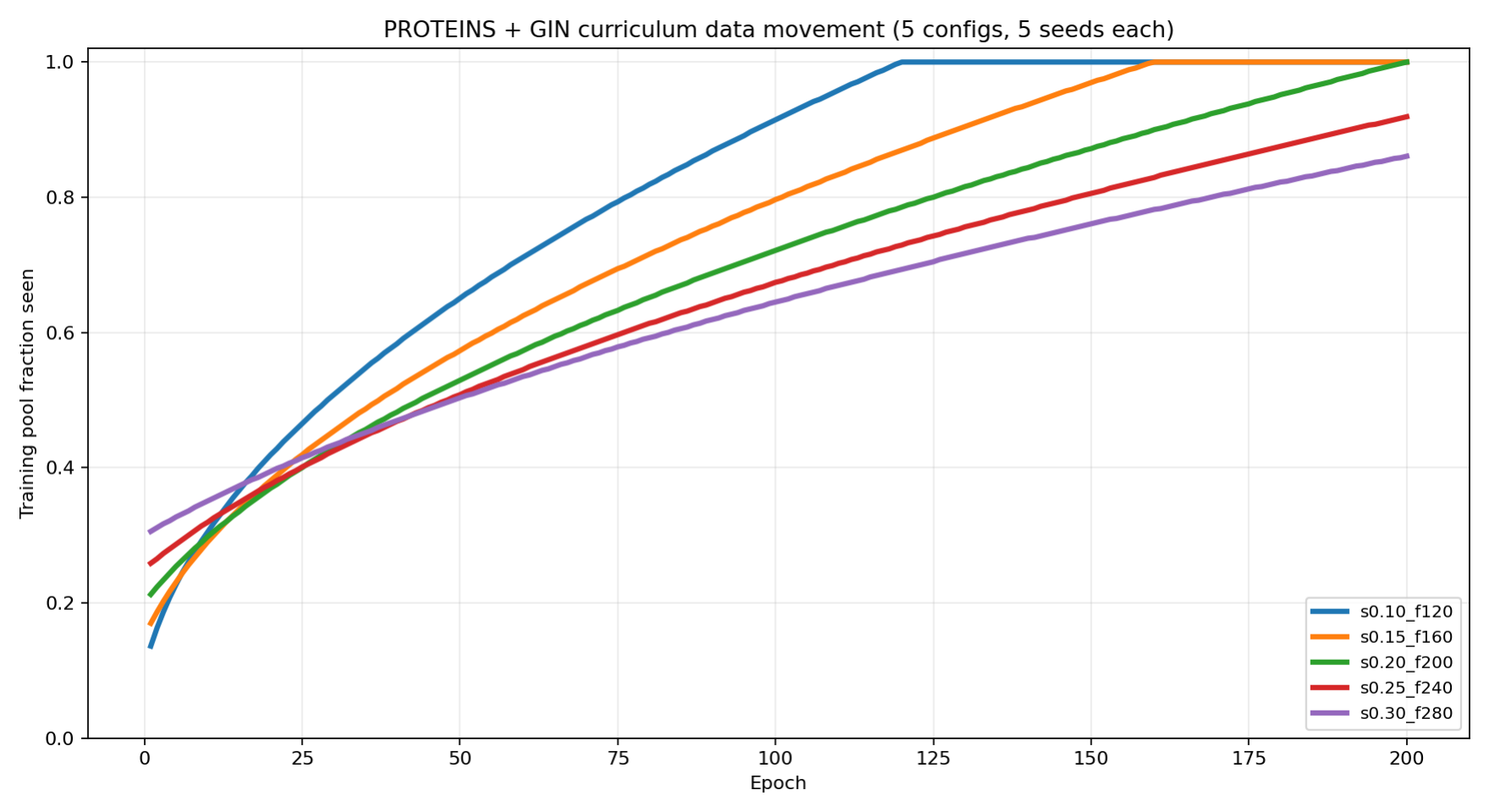}\\[-2pt]
    \textbf{(b) Coupled $(c_0,T)$ sweep}
  \end{minipage}

  \vspace{5pt}

  \begin{minipage}{0.485\textwidth}
    \centering
    \includegraphics[width=\linewidth]{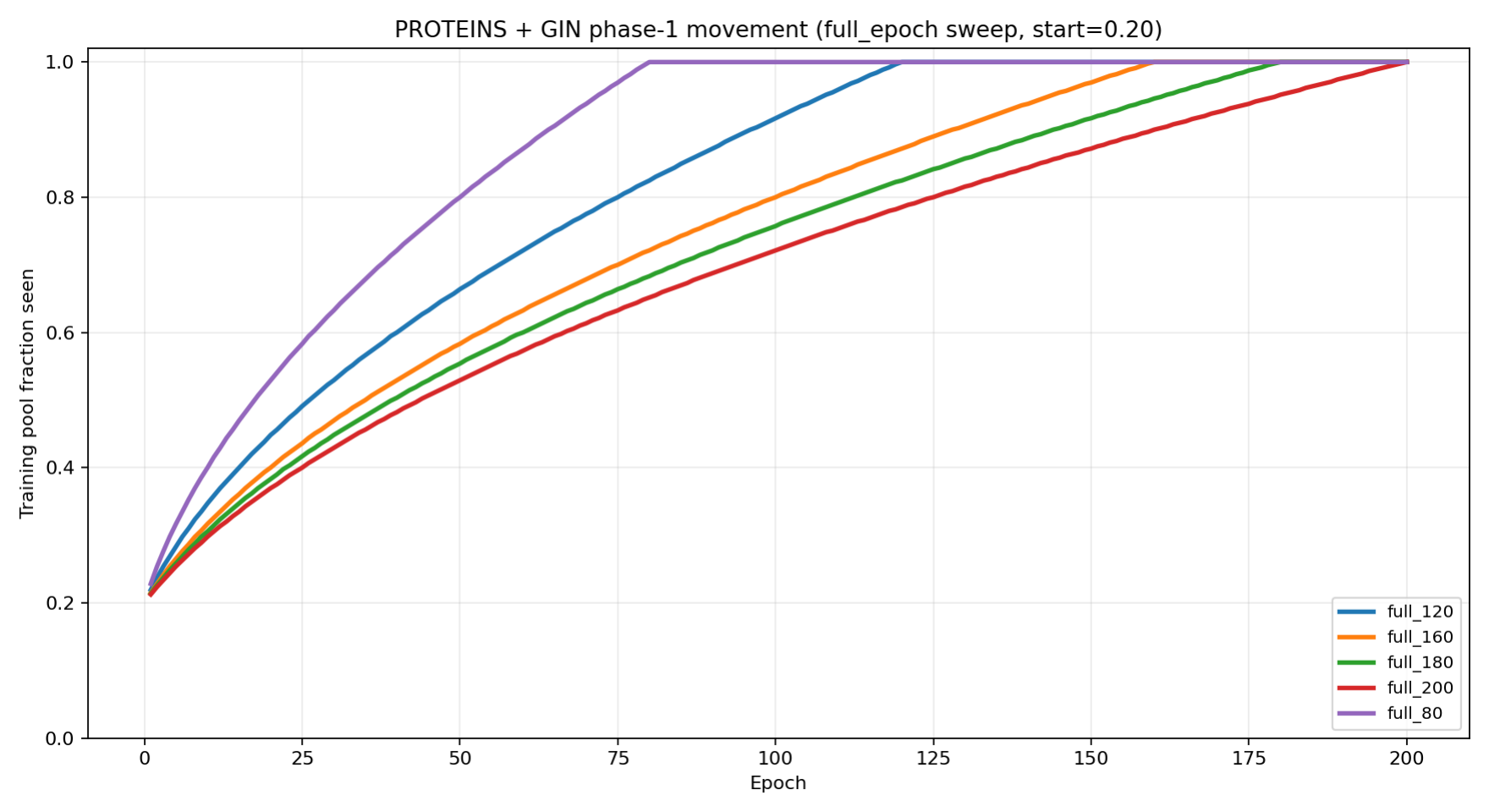}\\[-2pt]
    \textbf{(c) Full-exposure epoch sweep}
  \end{minipage}
  \hfill
  \begin{minipage}{0.485\textwidth}
    \centering
    \includegraphics[width=\linewidth]{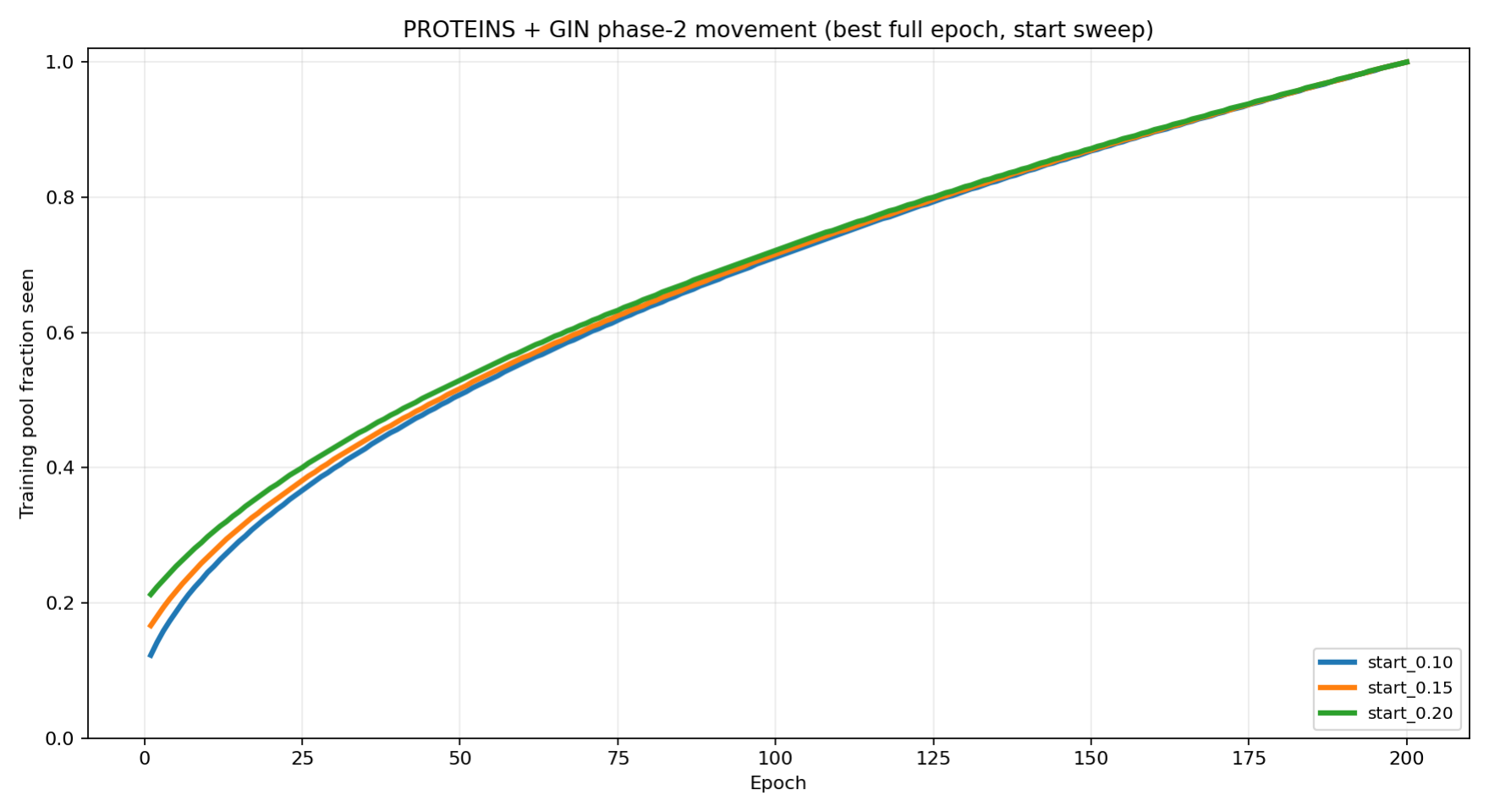}\\[-2pt]
    \textbf{(d) Initial-competence sweep}
  \end{minipage}
  \caption{Training-pool exposure trajectories for the pacing
  analyses. The vertical axis is the exposed fraction of the ranked
  training pool, not model accuracy.}
  \label{fig:supp_pacing}
\end{figure}

\FloatBarrier
\clearpage

\section{Hyperparameter-Tuning Configurations}
\label{sec:supp_tuning}

Table~\ref{tab:supp_configurations} reports the selected settings for
the additional tuning analysis. These settings are not the defaults
used for the principal comparison in the main paper.

\begin{table}[H]
\centering
\footnotesize
\setlength{\tabcolsep}{9pt}
\renewcommand{\arraystretch}{0.84}

\textbf{(a) GIN configurations}\\[2pt]
\begin{tabular}{lccc}
  \toprule
  \textbf{Parameter} & \textbf{NCI1} & \textbf{PROTEINS} & \textbf{MUTAG} \\
  \midrule
  Epochs              & 180       & 200       & 200 \\
  Batch size          & 50        & 16        & 16 \\
  Optimizer           & Adam      & Adam      & Adam \\
  Learning rate       & 0.01      & 0.0006    & 0.0006 \\
  Weight decay        & 0         & 0.001     & 0.001 \\
  LR scheduler        & Constant & Cosine    & Cosine \\
  Minimum LR          & $10^{-5}$& $10^{-5}$ & $10^{-5}$ \\
  Initial competence  & 0.25      & 0.25      & 0.25 \\
  Full-exposure epoch & 140       & 140       & 140 \\
  Curriculum power    & 1.5       & 1.5       & 1.5 \\
  Workers             & 4         & 4         & 4 \\
  Pinned memory       & True      & True      & True \\
  \bottomrule
\end{tabular}

\vspace{5pt}

\textbf{(b) GCN configurations}\\[2pt]
\begin{tabular}{lccc}
  \toprule
  \textbf{Parameter} & \textbf{NCI1} & \textbf{PROTEINS} & \textbf{MUTAG} \\
  \midrule
  Epochs              & 180               & 200       & 160 \\
  Batch size          & 50                & 50        & 16 \\
  Optimizer           & Adam              & Adam      & Adam \\
  Learning rate       & 0.01              & 0.002     & 0.0006 \\
  Weight decay        & 0                 & $10^{-4}$ & 0.001 \\
  LR scheduler        & Constant          & Constant  & Cosine \\
  Minimum LR          & $5\!\times\!10^{-6}$ & $10^{-5}$ & $10^{-5}$ \\
  Initial competence  & 0.25              & 0.25      & 0.25 \\
  Full-exposure epoch & 140               & 200       & 140 \\
  Curriculum power    & 1.5               & 1.5       & 1.5 \\
  Workers             & 4                 & 4         & 4 \\
  Pinned memory       & True              & True      & True \\
  \bottomrule
\end{tabular}

\vspace{5pt}

\textbf{(c) GAT configurations}\\[2pt]
\begin{tabular}{lccc}
  \toprule
  \textbf{Parameter} & \textbf{NCI1} & \textbf{PROTEINS} & \textbf{MUTAG} \\
  \midrule
  Epochs              & 200               & 200               & 160 \\
  Batch size          & 32                & 50                & 16 \\
  Optimizer           & Adam              & Adam              & Adam \\
  Learning rate       & 0.01              & 0.002             & 0.0008 \\
  Weight decay        & 0                 & $10^{-4}$         & 0.001 \\
  LR scheduler        & Constant          & Constant          & Cosine \\
  Minimum LR          & $5\!\times\!10^{-6}$ & $5\!\times\!10^{-4}$ & $10^{-5}$ \\
  Initial competence  & 0.25              & 0.25              & 0.25 \\
  Full-exposure epoch & 140               & 200               & 140 \\
  Curriculum power    & 1.5               & 1.5               & 1.5 \\
  Workers             & 4                 & 4                 & 4 \\
  Pinned memory       & False             & True              & True \\
  \bottomrule
\end{tabular}

\vspace{5pt}

\textbf{(d) Tuned test accuracy (\%)}\\[2pt]
\begin{tabular}{lccc}
  \toprule
  \textbf{Backbone} & \textbf{MUTAG} & \textbf{PROTEINS} & \textbf{NCI1} \\
  \midrule
  GCN & 74.73$_{8.65}$ & 71.96$_{2.65}$ & 68.81$_{3.05}$ \\
  GAT & 70.52$_{2.88}$ & 72.32$_{1.41}$ & 61.36$_{2.43}$ \\
  GIN & 85.26$_{4.40}$ & 75.53$_{4.75}$ & 81.61$_{1.79}$ \\
  \bottomrule
\end{tabular}

\caption{Selected configurations and results for the limited
hyperparameter-tuning analysis. Accuracy subscripts denote standard
deviation over five random seeds.}
\label{tab:supp_configurations}
\end{table}

\FloatBarrier

\section{Tag Entropy Distributions}
\label{sec:supp_distributions}

\begin{figure}[H]
  \centering
  \begin{minipage}{0.485\textwidth}
    \includegraphics[width=\linewidth]{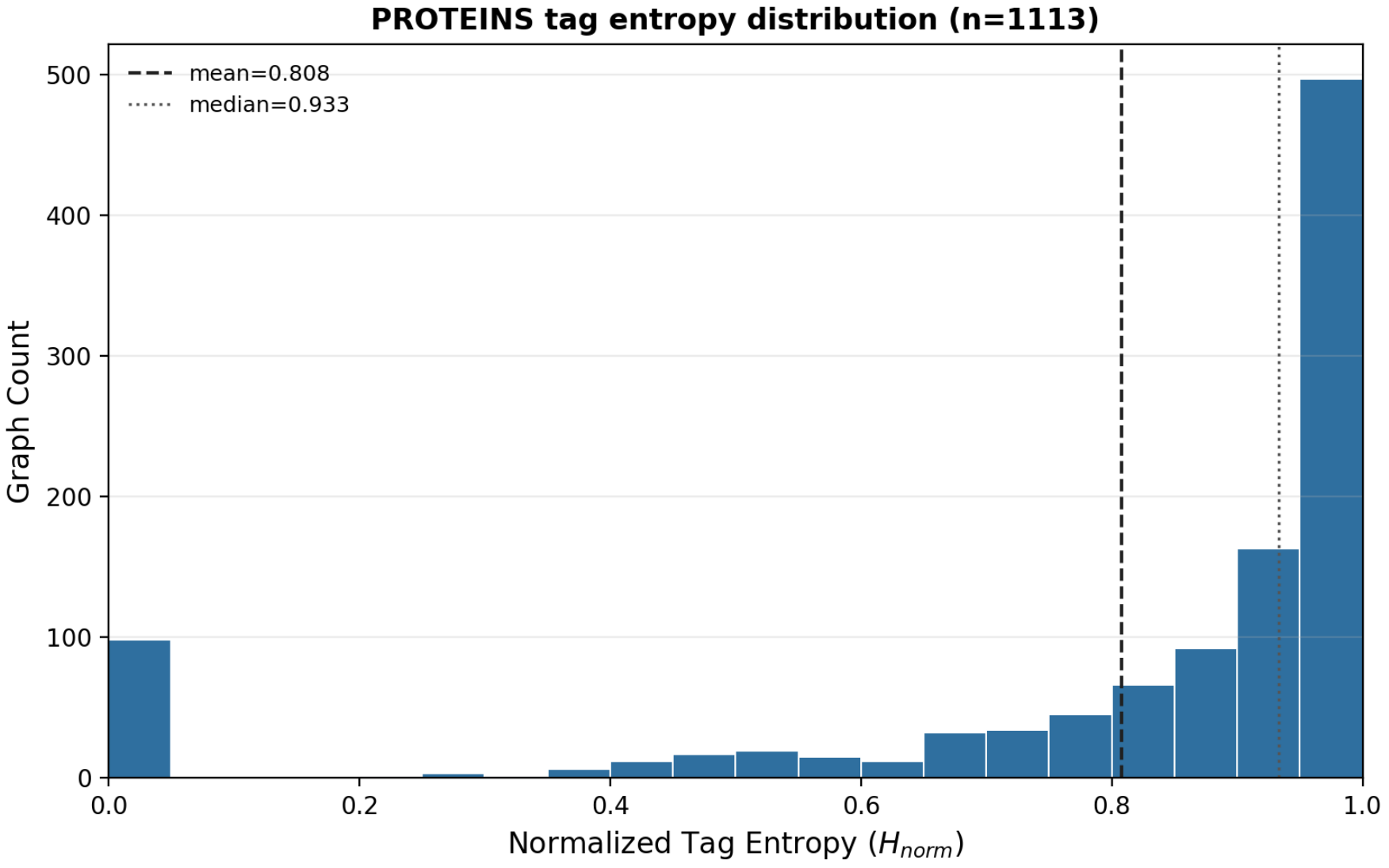}\\[-2pt]
    \centering\textbf{(a) PROTEINS}
  \end{minipage}
  \hfill
  \begin{minipage}{0.485\textwidth}
    \includegraphics[width=\linewidth]{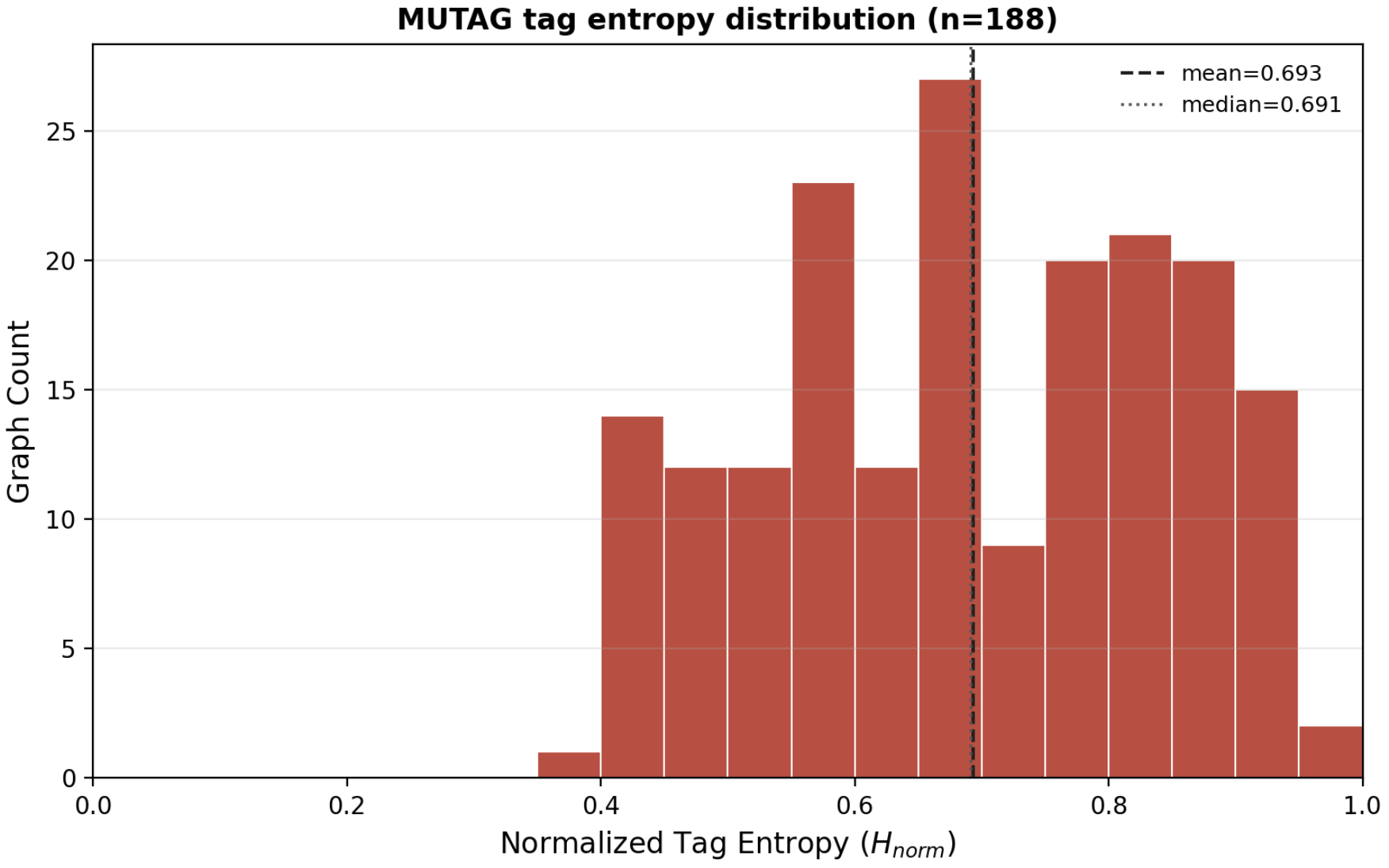}\\[-2pt]
    \centering\textbf{(b) MUTAG}
  \end{minipage}

  \vspace{5pt}

  \begin{minipage}{0.485\textwidth}
    \includegraphics[width=\linewidth]{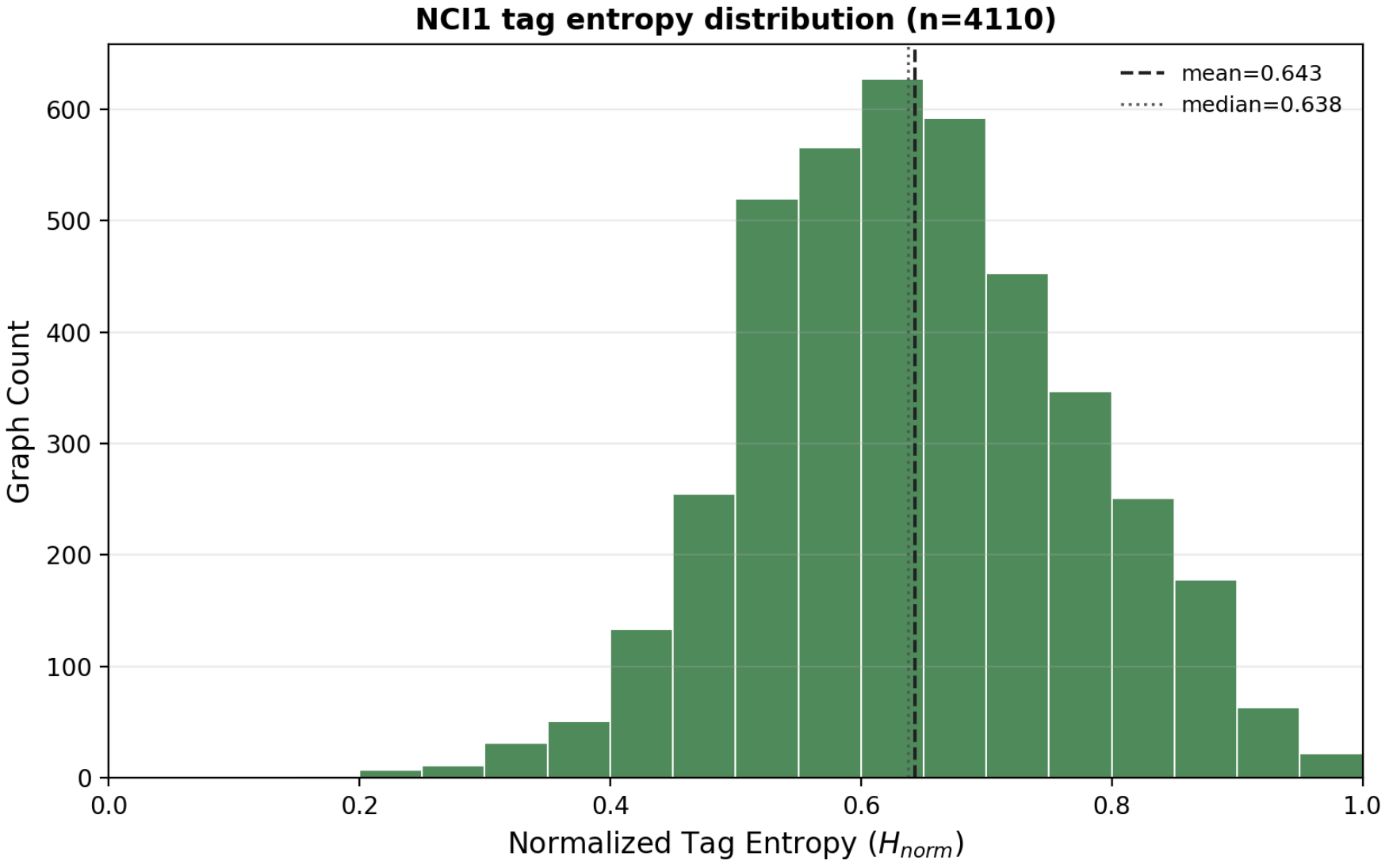}\\[-2pt]
    \centering\textbf{(c) NCI1}
  \end{minipage}
  \hfill
  \begin{minipage}{0.485\textwidth}
    \includegraphics[width=\linewidth]{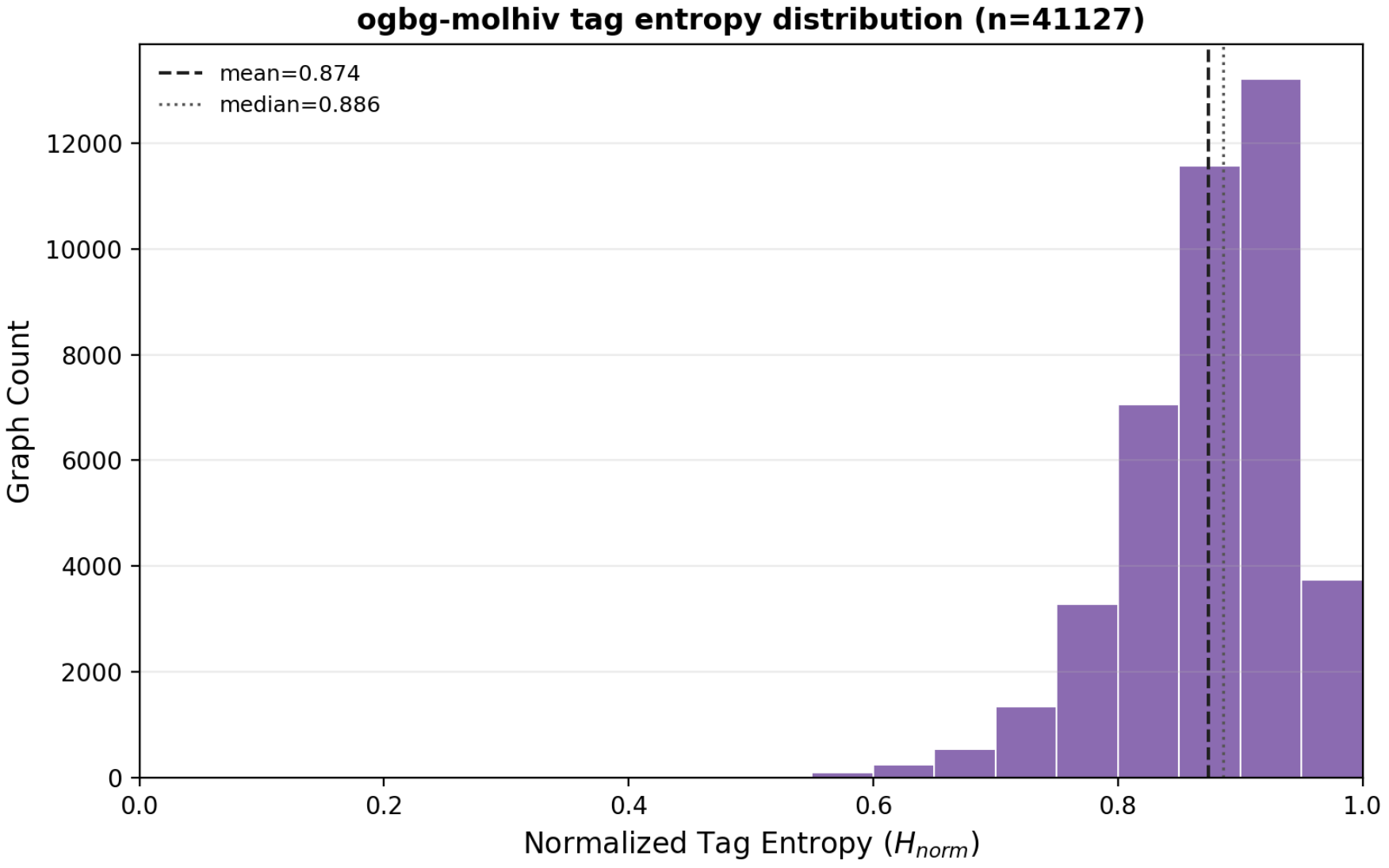}\\[-2pt]
    \centering\textbf{(d) OGBG-MOLHIV}
  \end{minipage}
  \caption{Normalized graph-level Tag Entropy distributions.}
  \label{fig:supp_distributions}
\end{figure}

The distributions in Figure~\ref{fig:supp_distributions} confirm that
Tag Entropy provides non-degenerate, dataset-dependent rankings.

\FloatBarrier

\section{Representative Graph Visualizations}
\label{sec:supp_visualizations}

\begin{figure}[H]
  \centering
  \begin{minipage}{0.485\textwidth}
    \includegraphics[width=\linewidth]{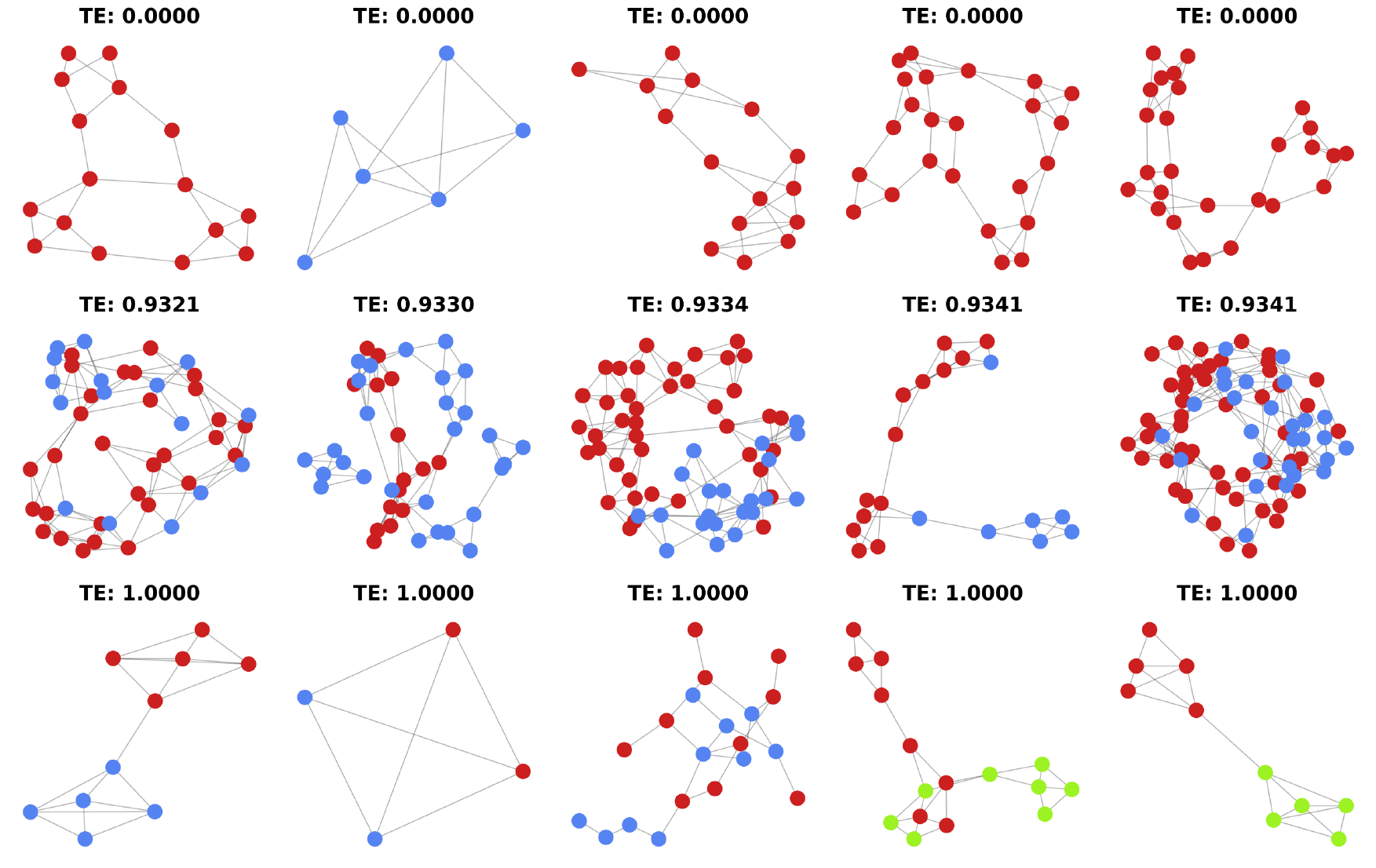}\\[-2pt]
    \centering\textbf{(a) PROTEINS}
  \end{minipage}
  \hfill
  \begin{minipage}{0.485\textwidth}
    \includegraphics[width=\linewidth]{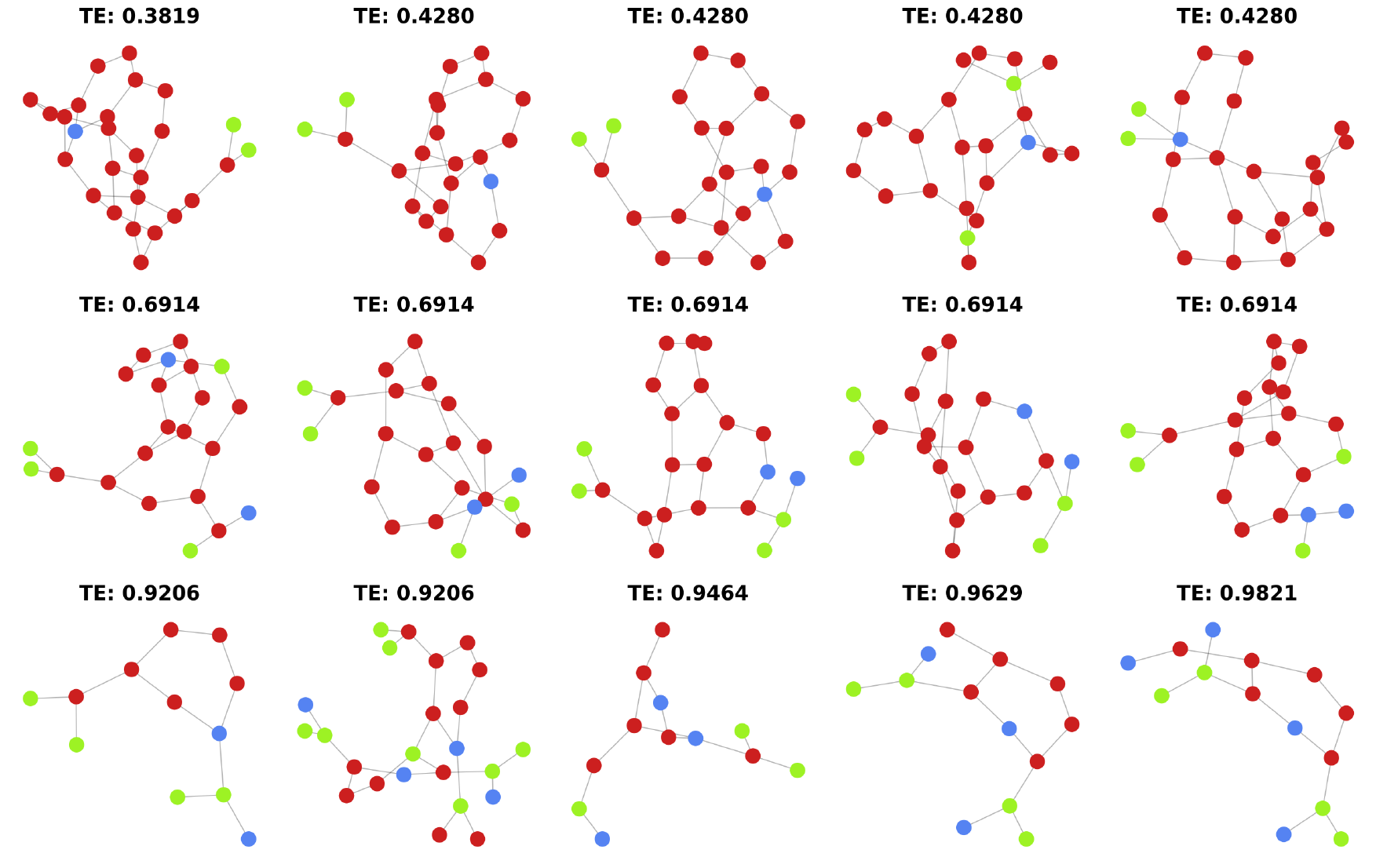}\\[-2pt]
    \centering\textbf{(b) MUTAG}
  \end{minipage}

  \vspace{5pt}

  \begin{minipage}{0.485\textwidth}
    \includegraphics[width=\linewidth]{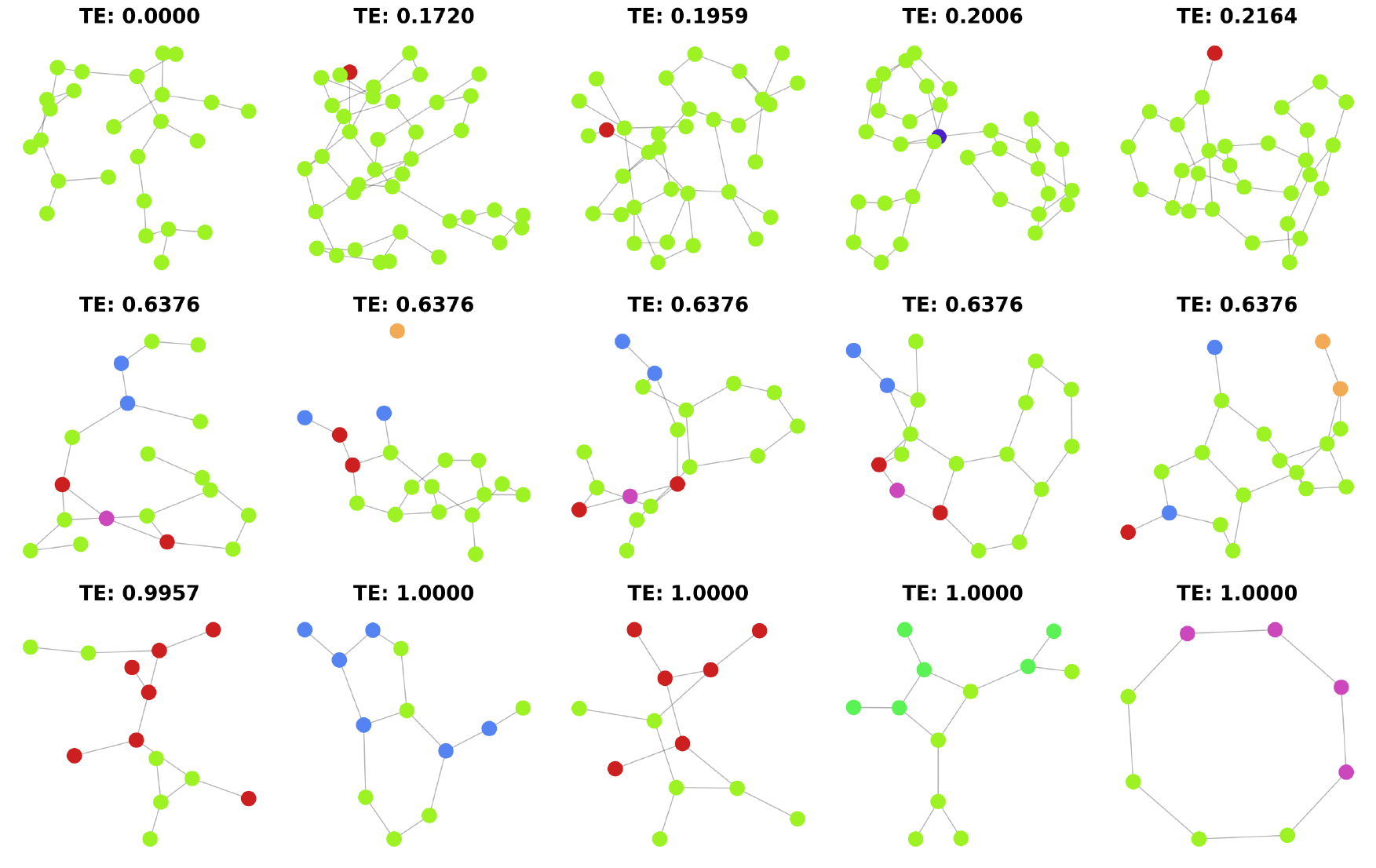}\\[-2pt]
    \centering\textbf{(c) NCI1}
  \end{minipage}
  \hfill
  \begin{minipage}{0.485\textwidth}
    \includegraphics[width=\linewidth]{ogbg_molhiv_tag_entropy_samples.pdf}\\[-2pt]
    \centering\textbf{(d) OGBG-MOLHIV}
  \end{minipage}
  \caption{Representative graphs across Tag Entropy levels. The
  OGBG-MOLHIV visualization also appears in the main paper.}
  \label{fig:supp_visualizations}
\end{figure}

Figure~\ref{fig:supp_visualizations} shows representative samples at
different Tag Entropy levels. Node colors denote categorical tag
states; higher entropy indicates a more even tag distribution, not
necessarily more tag types.

\end{document}